\documentclass[twoside]{article}

\usepackage[preprint]{aistats2027}

\usepackage{graphicx}
\usepackage{float}
\usepackage{algorithm}
\usepackage{booktabs}
\usepackage{subcaption}
\usepackage{algpseudocode}
\usepackage{amssymb,amsmath,amsthm,amsfonts,bbm,bm,mathrsfs,xcolor}
\usepackage{mhequ}
\usepackage{mathabx}
\usepackage[numbers]{natbib}
\usepackage[colorlinks,citecolor=blue,urlcolor=blue,filecolor=blue,backref=page]{hyperref}
\usepackage{accents,url}
\usepackage{multirow}
\usepackage[colorinlistoftodos,prependcaption,textsize=tiny]{todonotes}

\newcommand{\be}{\begin{equs}}
\newcommand{\ee}{\end{equs}}

\numberwithin{equation}{section}
\theoremstyle{plain}
\newtheorem{theorem}{Theorem}

\newtheorem{corollary}{Corollary}
\newtheorem{lemma}{Lemma}
\newtheorem{proposition}{Proposition}

\newtheorem{definition}{Definition}

\hypersetup{
  pdftitle={Deep Generative Modeling for Functional Data: A Variational Autoencoder Approach},
  pdfauthor={Ruizheng Bai, Rajarshi Guhaniyogi, Bani Mallick}
}

\begin{document}

\twocolumn[

\aistatstitle{Deep Generative Modeling for Functional Data: A Variational Autoencoder Approach}

\aistatsauthor{Ruizheng Bai \And Rajarshi Guhaniyogi \And Bani Mallick}

\aistatsaddress{Department of Statistics, Texas A\&M University} ]

\begin{abstract}
Functional regression provides a flexible framework for relating scalar covariates to functional outcomes, but existing methods often rely on linear low-rank representations or prespecified covariance structures to model subject-specific variation. We propose a functional regression variational autoencoder (FRVAE) based on a varying-coefficient formulation, where subject-specific coefficient functions lie on a low-dimensional manifold learned through shared basis functions and a nonlinear mapping. This construction avoids prespecifying a covariance kernel while retaining low-rank functional structure and allowing richer nonlinear representations. Through simulations and spatiotemporal applications, we show that FRVAE effectively recovers latent functions, provides informative uncertainty quantification, and remains competitive with classical functional regression, Gaussian process, and neural representation-learning methods.
\end{abstract}

\section{Introduction}

Many modern scientific studies collect data that are naturally viewed as realizations of functions rather than conventional finite-dimensional vectors. Examples include longitudinal trajectories, wearable sensor measurements, environmental fields, and neuroimaging signals. In practice, however, the underlying functions are observed only through finitely many noisy measurements, often collected at subject-specific and irregular locations. Functional data analysis (FDA) provides a statistical framework for modeling such data by exploiting structure across both the functional domain and the population of subjects. Classical approaches represent functional variation using low-dimensional latent components and impose structure through smoothness, basis expansions, covariance models, and dimension reduction \citep{yao2005functional,morris2015functional}. In contrast, modern machine learning approaches learn latent representations adaptively through flexible nonlinear mappings, such as autoencoders and transformers, but often without explicitly preserving the low-rank functional structure central to classical FDA.

Our goal is to bridge the structured and interpretable modeling framework of classical FDA with the flexibility of modern nonlinear representation learning. We propose a functional regression variational autoencoder (FRVAE), a generative framework built on function-on-scalar regression. Observed covariates enter through functional coefficient processes, while subject-specific variation is represented through an explicit finite-rank latent functional process with shared basis functions and subject-specific latent variables. A nonlinear transformation of this latent process allows the model to capture complex functional variation while retaining an explicit low-dimensional structure.

Our contributions are as follows:
\begin{itemize}
\item We introduce a structured VAE that combines low-rank functional representations with nonlinear transformations, extending classical functional regression beyond linear latent variation while retaining an explicit functional structure.

\item We derive a nested permutation-invariant encoder architecture tailored to the proposed model and show that finite-dimensional DeepSets-type representations can approximate the log-likelihood arbitrarily well, with high probability, uniformly over compact parameter sets.

\item Through simulations and real-world air-quality data, we demonstrate competitive predictive performance and uncertainty quantification compared with classical baselines and machine learning methods.
\end{itemize}

\section{Related Literature}

\paragraph{Basis-based and low-rank functional modeling}
A central strategy in functional data analysis is to represent infinite-dimensional functional variation through a finite-dimensional structure. Common approaches include basis expansions, covariance-operator decompositions, and low-rank random-effects representations. Basis-based methods approximate functions using a finite collection of spline, Fourier, wavelet, or other basis functions, often combined with roughness penalties to enforce smoothness \citep{ramsay2005functional,morris2015functional}. Covariance-based methods instead characterize functional variation through the spectral decomposition of a covariance operator, with functional principal component analysis (FPCA) providing a canonical low-rank representation in which each subject-specific function is expressed through shared eigenfunctions and subject-specific scores. Extensions of FPCA to sparse and irregularly observed functional data estimate population-level mean and covariance structure across subjects and recover individual scores through conditional prediction \citep{yao2005functional,hall2006properties}. Related functional mixed-effects and random-coefficient models introduce low-dimensional random functional components to capture subject-specific deviations around population-level functional effects \citep{morris2015functional}. These approaches provide effective dimension reduction, regularization, and interpretable summaries of functional variation. However, they are generally tied to linear combinations of a finite set of basis functions, eigenfunctions, or random-effect components, which may be restrictive when the underlying subject-specific variation has a nonlinear low-dimensional structure.

\paragraph{Machine learning \& representation learning}
Modern machine learning provides a more flexible approach to functional dimension reduction by learning low-dimensional representations through nonlinear mappings. Neural architectures can adaptively learn basis functions, latent coordinates, or feature maps that better capture complex nonlinear structure. Recent work in functional data analysis has explored neural networks for learning data-adaptive functional bases \citep{yao2021deep}, autoencoder-based representations of functional observations \citep{wu2024functional}, and attention- or transformer-based models for sparsely observed functional data \citep{hong2024sand}. Neural processes provide a complementary probabilistic framework for learning
distributions over functions from sets of observed input--output pairs, and
naturally accommodate sparse and irregular observations
\citep{garnelo2018conditional,garnelo2018neural,kim2019attentive}.Related developments in operator learning have also introduced autoencoding architectures that act directly on function-valued inputs and outputs \citep{seidman2023variational}. These approaches substantially increase representational flexibility and can capture modes of functional variation that may be difficult to express using conventional linear basis expansions. However, many existing neural approaches are primarily designed for reconstruction, interpolation, or prediction of observed trajectories, and do not explicitly preserve the structured low-rank latent organization and regression interpretation central to classical functional models.

\paragraph{Probabilistic latent-variable models.}
Another line of work combines probabilistic latent-variable models with Gaussian process (GP) priors to capture structured dependence in longitudinal or functional observations. Representative examples include Gaussian process latent variable models (GPLVMs) and covariate-adjusted GPLVMs, which incorporate observed covariates through kernel structures in the latent GP. More recent approaches combine Gaussian processes with variational autoencoders (VAEs). GP-VAE models temporal dependence in the latent representation through a GP prior, while the longitudinal variational autoencoder (L-VAE) uses multi-output additive GP priors to incorporate longitudinal dependence and covariate effects \citep{lawrence2005probabilistic,martens2019covariate,fortuin2020gpvae,ramchandran2021longitudinal}. These models combine nonlinear representation learning with probabilistic inference and provide a natural mechanism for uncertainty quantification.

However, the dependence and smoothness of these GP methods across functional locations are largely determined by a prespecified covariance kernel. Through the Karhunen-Loeve expansion, a GP can be represented in terms of the eigenfunctions of its covariance operator. Thus, the functional smoothness and spectral decay of the induced variation are strongly shaped by the chosen kernel. When the covariance structure is misspecified, the representation may oversmooth or fail to capture important modes of subject-specific heterogeneity, potentially degrading predictive performance. This motivates probabilistic functional representations that learn latent structure more adaptively rather than relying primarily on a prespecified covariance family.

Our VAE framework combines the structural regularization of classical FDA, the flexibility of nonlinear representation learning, and the uncertainty quantification of probabilistic latent-variable models. Unlike linear low-rank FDA models, it allows subject-specific functional variation to evolve through a learned nonlinear map. Unlike GP-based latent models, it does not rely on a prespecified covariance kernel to determine the geometry of the latent process, yielding a structured yet adaptive probabilistic representation for subject-specific functional coefficients.

\section{Method}

\subsection{Data generating process}
Suppose that, for subject $i=1,\ldots,N$, we observe a noisy functional response $Y_i$ over a compact domain $D \subseteq \mathbb R^p$,  together with covariates \(X_i(u)\in\mathcal X\subseteq\mathbb R^d\) associated with each functional location \(u\in D\), which may include both subject-level and location-varying components. We write
\[
\begin{aligned}
Y_i(u) &= f_i(u) + \varepsilon_i(u), \qquad u \in D, \\
f_i &: D \rightarrow \mathbb R.
\end{aligned}
\]
More specifically, we assume the following hierarchical generative model:
\begin{align*}
\operatorname{vec}(C_i) 
    &\sim \mathcal N_{rq}(0,I_{rq}), \\
    \theta_i(u) &= C_i b(u), \\
    \alpha_i(u) \mid \theta_i(u) &\sim \mathcal N_d\!\left( T\!\left(\theta_i(u)\right), \sigma_\alpha^2 I_d \right), \\
    Y_i(u) \mid \alpha_i(u), X_i(u) &\sim \mathcal N\!\left( X_i^\top(u) \alpha_i(u), \sigma_y^2 \right),
\end{align*}
where $b(u)\in\mathbb R^q$ are basis functions, $C_i\in\mathbb R^{r\times q}$ is a subject-specific latent coefficient matrix, and $T:\mathbb R^r\rightarrow\mathbb R^d$ is some nonlinear mapping. 

We assume that the coefficient functions are generated through a latent process
$\theta_i(u)\in\mathbb{R}^r$. The representation $\theta_i(u)=C_i b(u)$ imposes a low-rank functional structure on the subject-specific latent process. The shared basis $b(u)$ captures common variation over the domain while the random coefficients $C_i$ encode subject-specific heterogeneity. We assume the basis functions are orthonormal over $D$, i.e.,
$\int_D b_\ell(u)b_m(u)\,du=\delta_{\ell m}$, where $\delta_{\ell m}$ denotes the Kronecker delta function, which equals to $1$ if $\ell=m$ and $0$ otherwise. This constraint reduces scale ambiguity and scale non-identifiability in the latent representation, and also facilitates more stable optimization. The nonlinear map $T$ then transforms the low-dimensional latent process into the varying-coefficient vector $\alpha_i(u)$, allowing the model to capture nonlinear functional structure beyond linear basis-expansion models.

\paragraph{Functional regression settings.} The observation model encompasses several widely used functional regression formulations. 
For example, when $u=t$ and $X_i\in\mathbb R^d$ contains subject-level scalar covariates,
\[
Y_i(t)=X_i^\intercal\alpha_i(t)+\varepsilon_i(t),
\]
which corresponds to a functional varying-coefficient regression model
\citep{hoover1998nonparametric,morris2015functional}. The formulation also extends naturally to spatiotemporal data. 
Let $u=(t,s)\in\mathcal T\times\mathcal S$ denote a joint spatiotemporal index. Then
\[
Y_i(t,s)=X_i^\intercal\alpha_i(t,s)+\varepsilon_i(t,s),
\]
where $\alpha_i(t,s)$ varies jointly over space and time and the basis $b(t,s)$ represents structure over the full spatiotemporal domain
\citep{nietobarajas2020bayesian,lei2025bktr}. 
Alternatively, spatial basis evaluations may be included in $X_i(u)$, yielding a low-rank spatial representation with time-varying coefficients
\citep{cressie2010fixed,cressie2022basis}. 

\subsection{Amortized Variational Inference}
To simplify notation, we organize the observed data at two levels. For subject $i$, let
\[
\mathcal D_i=\{(u_{ij},\mathcal D_{ij})\}_{j=1}^{J},
\qquad
\mathcal D_{ij}=\{(X_{ijk},Y_{ijk})\}_{k=1}^{K},
\]
where $\mathcal D_i$ denotes the complete subject-level dataset and $\mathcal D_{ij}$ denotes the location-level data associated with the $j$th distinct functional index $u_{ij}$. We further let
$\mathcal D=\{\mathcal D_i\}_{i=1}^N$ denote the full observed dataset. For notational simplicity, we assume that each subject is observed at $J$ distinct functional indices with $K$ observations at each index. Here, \(X_{ijk}\) denotes the covariate vector associated with the \(k\)th observation at functional index \(u_{ij}\), allowing covariates to vary across repeated observations. Unequal numbers of observations can be handled by masking irrelevant points, so the extension to subject-specific $J_i$ and $K_{ij}$ is straightforward.\\

Our goal is to infer the subject-specific latent coefficient matrices $C_i$ and the observation variance $\sigma_y^2$, while jointly learning the basis functions $b(u)$ and the nonlinear transformation $T$. We use an amortized variational family with mean-field assumption as
\begin{equation}\label{eq:AVI}
    q_{\psi}^*(C_{1:N},\sigma_y^2\mid \mathcal{D}) = q_{\lambda}(\sigma_y^2)\prod_{i=1}^N q_\psi(C_i \mid \mathcal{D}_i, \sigma_y^2)
\end{equation}
where
\begin{equation}
q_\psi(C_i\mid\mathcal D_i,\sigma_y^2)
=
\mathcal N\!\left(
\mu_\psi(\mathcal D_i,\sigma_y^2),
\Sigma_\psi(\mathcal D_i,\sigma_y^2)
\right)
\end{equation}
Note that $q_\lambda(\sigma_y^2)$ is a global variational distribution shared by all subjects while the mappings \(\mu_{\psi}(\cdot)\) and \(\Sigma_{\psi}(\cdot)\) are parameterized by deep neural network. Following the standard practice, the variational posterior distribution of each entries of $C_i$ is assumed to be independent. Therefore for simplicity, we only track the elementwise variance of $C_i$ thus \(\Sigma_{\psi}(\mathcal{D}_i, \sigma_y^2)\) has the same dimension as $C_i$. In addition, the variational family of \(\sigma_y^2\) is chosen globally and does not depend on a particular subject $i$. 

However, we are not free to choose an arbitrary neural network parameterization. Since the variational mean and variance are functions of the unordered subject-level observations, the encoder should be permutation invariant with respect to the tuples \((u_{ij},\mathcal D_{ij})\). In section \ref{sec:permutation}, we first show that the posterior distribution itself is permutation invariant with respect to the observed data. We then show that the posterior objective can be approximated through finitely many permutation-invariant features, which admit a DeepSets-type neural representation. Finally, a variational head is placed on top of the learned representation to parameterize the variational posterior, while preserving permutation invariance.

\subsection{Permutation-Invariant Encoder}
\label{sec:permutation}
We start by defining permutation invariant functions and show posterior distribution is permutation invariant with respect to the observed data.
\begin{definition} A function \(f\) defined on a collection of observations
\[
\mathcal D=(z_1,\ldots,z_n)
\]
is permutation invariant if, for every permutation \(\pi\) of \(\{1,\ldots,n\}\),
\[
f(z_1,\ldots,z_n)
=
f(z_{\pi(1)},\ldots,z_{\pi(n)}).
\]
\end{definition}

\begin{proposition}[Nested permutation invariance of the posterior]\label{prop:posterior invariance}
Under the proposed generative model, the posterior distribution
\[
p(C_i\mid \mathcal D_i,\sigma_y^2)
\]
is invariant to two types of permutations:

\begin{enumerate}
    \item permutations of the observations \((X_{ijk},Y_{ijk})\) within each block
    \[
    \mathcal D_{ij}=\{(X_{ijk},Y_{ijk})\}_{k=1}^K;
    \]
    \item permutations of the index-labeled blocks \((u_{ij},\mathcal D_{ij})\) within
    \[
    \mathcal D_i=\{(u_{ij},\mathcal D_{ij})\}_{j=1}^J.
    \]
\end{enumerate}
\end{proposition}

Existing representation results for permutation-invariant functions show that continuous functions defined on finite collections of multivariate vectors admit finite-dimensional sum-decomposable representations \citep{zaheer2017deepsets,edward2022approximation,tabaghi2024universal}. In particular, Tabaghi and Wang~\citep{tabaghi2024universal} establish such representations for multisets of vectors in finite-dimensional Euclidean spaces. This result applies directly to the observations within each location-specific set $\mathcal D_{ij}$, whose elements $(X_{ijk},Y_{ijk})$ are multivariate vectors. It also motivates a second invariant aggregation across locations after each $\mathcal D_{ij}$ has been mapped to a finite-dimensional representation. We summarize the relevant representation result below and then show how the posterior objective induced by our generative model admits this nested permutation-invariant structure.
\begin{lemma}[Tabaghi and Wang, 2024, Theorem 3]\label{lem: deepsets}
Let $\mathcal{X} \subset \mathbb{R}^d$ be compact and let $M$ be fixed.
For any continuous permutation-invariant function
\[
f : \mathcal{X}^M \to \mathbb{R}^p,
\]
there exist finite-dimensional continuous maps $\phi$ and $\rho$ such that
\[
f(x_1,\ldots,x_M)
=
\rho\!\left(
\sum_{m=1}^M \phi(x_m)
\right).
\]
\end{lemma}

Lemma~\ref{lem: deepsets} characterizes generic permutation-invariant maps. In our setting, permutation invariance arises at two levels, both within each location-specific dataset $\mathcal D_{ij}$ and across the collection of location-level pairs $(u_{ij},\mathcal D_{ij})$. This suggests a nested representation in which each $\mathcal D_{ij}$ is first summarized by an invariant map, after which the resulting location-level representations are aggregated invariantly across $j$. We next show that the posterior objective induced by our generative model admits this nested structure.

To formalize this structure, we first express the log posterior in terms of its likelihood contribution. By Bayes' rule,
\[
\begin{aligned}
    &\log p(C_i\mid\mathcal D_i,\sigma_y^2) \\
    =&\log p(C_i) + \log p(\mathcal D_i\mid C_i,\sigma_y^2) - \log p(\mathcal D_i\mid\sigma_y^2).
\end{aligned}
\]
Thus given $\sigma_y^2$, the dependence of the posterior on $\mathcal D_i$ is determined by the likelihood contribution $\log p(\mathcal D_i\mid C_i,\sigma_y^2)$.

\begin{proposition}[Nested aggregation of the likelihood]
\label{prop2:nested_aggregation}
For each fixed $C_i$, there exist functions $h$ and $\phi$ such that
\[
\log p(\mathcal D_i\mid C_i,\sigma_y^2) = \sum_{j=1}^J
\phi(h_{ij},u_{ij};C_i,\sigma_y^2),
\]
where
\[
h_{ij} = h(\mathcal D_{ij};C_i,\sigma_y^2),
\]
and $h$ is permutation invariant with respect to the observations within each $\mathcal D_{ij}$. Consequently, the likelihood is permutation invariant with respect to permutations of the location-level pairs $(u_{ij},\mathcal D_{ij})$.
\end{proposition}

Although Proposition~\ref{prop2:nested_aggregation} gives an exact nested representation for each fixed \(C_i\), the corresponding map depends on the unknown latent coefficient \(C_i\) and therefore cannot be used directly as the encoder. The following theorem shows that the log-likelihood can still be approximated arbitrarily well, with high probability, using a finite-dimensional permutation-invariant representation of the observed data that is independent of \(C_i\).

\begin{theorem}[Approximation of the likelihood contribution]
\label{thm:posterior_approximation}

Assume that $\log p(\mathcal D_i\mid C_i,\sigma_y^2)$ is continuous. 
For any $\varepsilon>0$ and $\delta>0$, there exist finite-dimensional maps $h$ and $\phi$, a continuous function $\rho$, and a compact set $\mathcal K_\delta$ satisfying
\[
\mathbb P\left((h_i,u_i,C_i)\in\mathcal K_\delta\right)\geq 1-\delta,
\]
such that
\[
\sup_{\mathcal K_\delta}
\left|
\log p(\mathcal D_i\mid C_i,\sigma_y^2)
-
\rho\left(
\phi(h_i,u_i;\sigma_y^2),
C_i;\sigma_y^2
\right)
\right|
\leq \varepsilon,
\]
\[
\textbf{where} \quad
h_{ij}=h(\mathcal D_{ij};\sigma_y^2),
\qquad
h_i=(h_{i1},\ldots,h_{iJ}).
\]
Here, $h$ is permutation invariant with respect to the observations within each $\mathcal D_{ij}$, and $\phi(h_i,u_i;\sigma_y^2)$ is permutation invariant with respect to permutations of the location-level pairs $(h_{ij},u_{ij})$.
\end{theorem}

Theorem~\ref{thm:posterior_approximation} shows that the log-likelihood
$\log p(\mathcal D_i\mid C_i,\sigma_y^2)$ can be approximated through a
finite-dimensional permutation-invariant representation of the observed data, namely $h$ and $\phi$.
Since $\operatorname{vec}(C_i)\sim\mathcal N(0,I)$, the log-prior is a
finite-dimensional function of $C_i$ and is independent of the ordering of
the observations. Combining the two therefore yields a finite-dimensional
permutation-invariant approximation to the log posterior of
$C_i$. This invariant representation is then passed through a variational head to parameterize the mean and covariance of $q_\psi(C_i\mid\mathcal D_i,\sigma_y^2)$, thereby preserving permutation invariance in the amortized posterior. In addition, if $T$ is linear, the sufficient statistics acts as exact representation as shown in Appendix \ref{app:linear_case}. The sufficient statistics mixes $u_{ij}$ and we adopt set transformer encoder\citep{lee2019set} for learning the interactions more efficiently.

\subsection{Variational Objective}

We estimate model parameters and variational parameters by maximizing the evidence lower bound (ELBO). For the variational family defined in equation \ref{eq:AVI}, the ELBO is given by 
\begin{align}
\mathcal L(\psi,\lambda,\gamma)
&=
\mathbb E_{q_\psi q_\lambda} \left[ \log p_\gamma(Y\mid C_{1:N},\sigma_y^2,X) \right]
\nonumber\\
&\quad - \sum_{i=1}^N \mathbb E_{q_\lambda} \left[ D_\mathrm{KL}\!\left( q_\psi(C_i\mid\mathcal D_i,\sigma_y^2) \,\|\,p(C_i) \right) \right]
\nonumber\\
&\quad - D_\mathrm{KL}\!\left( q_\lambda(\sigma_y^2) \,\|\,p(\sigma_y^2) \right).
\label{eq:ELBO}
\end{align}

where $\gamma$ represents the parameters associated with the non-linear transformation $T$ and basis functions $b(t)$. The marginal likelihood and Gaussian KL terms admit closed-form expressions, their derivations are provided in Appendix.

Finally, let $\mathcal B \subset \{1,\dots,N\}$ denote a mini-batch of subjects with $|\mathcal B|=B$.
An unbiased stochastic estimator of the ELBO in \eqref{eq:ELBO} is
\begin{equation}\label{eq:elbo_minibatch}
\begin{aligned}
&\widehat{\mathcal L}(\psi,\lambda,\gamma) \\
= & \frac{N}{B}\sum_{i\in\mathcal B} \mathbb E_{q_\psi q_\lambda} \left[\log p_\gamma(Y_i\mid C_i,\sigma_y^2,X_i)\right] \\
- &\frac{N}{B}\sum_{i\in\mathcal B} \mathbb E_{q_\lambda(\sigma_y^2)} \left[ D_{\mathrm{KL}}\!\left( q_\psi(C_i\mid\mathcal D_i,\sigma_y^2) \,\|\,p(C_i) \right) \right] \\
-& D_{\mathrm{KL}}\!\left( q_\lambda(\sigma_y^2) \,\|\,p(\sigma_y^2)\right).
\end{aligned}
\end{equation}

\subsection{Reparameterization}

We use the standard reparameterization trick to obtain low-variance gradient estimates for the variational parameters. For subject \(i\), we sample
\[
C_i=\mu_\psi(\mathcal D_i,\sigma_y^2)+\Sigma_\psi^{1/2}(\mathcal D_i,\sigma_y^2)\odot\varepsilon_i,\qquad \varepsilon_i\sim\mathcal N(0,I).
\]
The sampled \(C_i\) is then used to evaluate the Monte Carlo estimate of the reconstruction term in the ELBO, and gradients are propagated through \(\mu_\psi\) and \(\Sigma_\psi\) by backpropagation.

\section{Model Implementation and Training}

\paragraph{Response standardization.}
For each distinct functional index \(u_{ij}\), the conditional covariance of \(Y_{ij}\) is
\[
\Sigma_{ij}^Y=\sigma_\alpha^2X_{ij}X_{ij}^{\intercal}+\sigma_y^2I_K.
\]
Let
\[
\Sigma_{ij}^Y=Q_{ij}\Lambda_{ij}Q_{ij}^{\intercal}
\]
be its eigendecomposition, where \(Q_{ij}\) contains the eigenvectors and \(\Lambda_{ij}\) is the diagonal matrix of corresponding eigenvalues. We standardize the inputs using the inverse square root of the conditional covariance,
\[
\widetilde Y_{ij}
=
Q_{ij}\Lambda_{ij}^{-1/2}Q_{ij}^{\intercal}Y_{ij},
\qquad
\widetilde X_{ij}
=
Q_{ij}\Lambda_{ij}^{-1/2}Q_{ij}^{\intercal}X_{ij}.
\]

The symmetric whitening transformation is permutation equivariant. For any permutation matrix \(P\),
\[
(P\Sigma_{ij}^Y P^\top)^{-1/2}
=
P(\Sigma_{ij}^Y)^{-1/2}P^\top.
\]
Therefore, permuting the observations before whitening is equivalent to whitening first and then applying the same permutation, preserving the permutation-invariant structure of the encoder.

\paragraph{Basis orthogonalization.}
The basis network learns an unconstrained non-orthogonal basis \(b(u)\). To improve scale identifiability, we orthogonalize the basis during decoding using a QR decomposition on a fixed reference grid under the empirical inner product
\[
\langle b_\ell,b_m\rangle_n=\frac{1}{n}\sum_{s=1}^n b_\ell(u_s)b_m(u_s).
\]
Specifically, if \(B=QR\) denotes the QR decomposition of the basis evaluation matrix \(B\), we use the orthogonalized basis \(b^\perp(u)=\sqrt{n}R^{-\intercal}b(u)\) in the decoder. Empirically, we also find that directly regularizing the basis norms gives similar performance and is often easier to optimize. The full algorithm is listed in Algorithm~\ref{alg:training} in Appendix.

\paragraph{Optimization.}
We employ several stabilization strategies during training. First, $\sigma_\alpha$ is set to be 0.01 for identifiability and avoiding trade-off with $\sigma_y$. In addition to the QR-based orthogonalization described above, we also implement an alternative strategy that only normalize the learned basis functions without enforcing exact orthogonality. This controls scale ambiguity while avoiding the additional optimization constraint. Interestingly, the learned basis functions sometimes become approximately orthogonal even without the hard constraint. Second, during the main optimization stage, we use the current residual RMSE to estimate the variational parameter $\lambda$. This estimate is recomputed at the end of each epoch and used to stabilize optimization of the encoder, decoder, and basis parameters. After the remaining model parameters have converged, the plug-in update is discontinued and the variational parameters governing the observation noise are optimized through the ELBO. Finally, instead of using a single deterministic warm-up, we repeatedly alternate between deterministic and stochastic phases during optimization. During deterministic phases, posterior sampling is disabled and variance variational head is frozen. Therefore only posterior mean is used in this phase. Stochastic sampling is restored in the alternating phases to update the variational uncertainty. Empirically, this alternating scheme helps the learned basis capture the dominant functional variation while maintaining stable uncertainty estimation.

\section{Simulation}

\begin{table*}[t]
\centering
\small
\setlength{\tabcolsep}{4pt}
\renewcommand{\arraystretch}{1.05}

\begin{tabular}{lcccccccc}
\toprule
Metric
& FRVAE
& FoSR + FPCA
& PACE
& GPFR
& SAND
& Neural Process
& c-GPLVM
& L-VAE \\
\midrule

\multicolumn{9}{c}{\textbf{RBF GP}} \\
\midrule

Dense RMSPE for $f$
& 0.421
& 1.192
& 1.185
& \textbf{0.402}
& 0.728
& 0.635
& 0.427
& \underline{0.414}
\\

Sparse RMSPE for $f$
& 0.379
& 1.016
& 1.014
& 0.381
& 0.672
& 0.571
& \underline{0.356}
& \textbf{0.345}
\\

Sparse RMSE for $y$
& 0.761
& 1.198
& 1.196
& \underline{0.690}
& 0.793
& 0.841
& 0.729
& \textbf{0.620}
\\

\midrule
\multicolumn{9}{c}{\textbf{Exponential GP}} \\
\midrule

Dense RMSPE for $f$
& \textbf{0.542}
& 0.844
& 0.845
& 0.696
& 1.621
& 0.727
& 0.674
& \underline{0.655}
\\

Sparse RMSPE for $f$
& \textbf{0.500}
& 0.631
& 0.794
& 0.627
& 1.363
& 0.672
& 0.600
& \underline{0.557}
\\

Sparse RMSE for $y$
& 0.827
& 1.032
& 1.032
& 0.883
& 1.514
& 0.926
& 0.861
& \textbf{0.806}
\\

\bottomrule
\end{tabular}

\caption{
Test-set prediction performance under RBF and exponential GP settings.
The best and second-best performances for each metric are shown in bold
and underlined, respectively.
}
\label{tab:simulation_prediction}
\vspace{-5mm}
\end{table*}

\paragraph{Related Models}In this section, we perform simulation studies and compare FRVAE with multiple classical functional-data baselines, i.e. principal analysis by conditional expectation(PACE) \citep{yao2005functional}, mean-adjusted FPCA(FORS + FPCA) \citep{jiang2010covariate}, Gaussian process functional regression (GPFR)\citep{shi2011gaussian}, transformer with Self-Attention on Derivatives (SAND) \citep{hong2024sand}, neural process (NP) \citep{garnelo2018neural,kim2019attentive, gordon2020convolutional}, covariate Gaussian process latent variable model (c-GPLVM) \citep{lawrence2004gaussian,martens2019covariate} and longtitudinal variational autoencoder(L-VAE) \cite{ramchandran2021longitudinal}. These baselines cover classical functional-data methods, GP-based functional regression, and neural probabilistic representation-learning approaches. We use RBF kernels for all GP-based baselines, as they provide a standard and widely used GP specification and enable a controlled comparison between correctly specified and misspecified covariance settings.

For each simulation, subjects are randomly split into training, validation, and test sets with proportions \(70\%\), \(15\%\), and \(15\%\), respectively. The validation set is used for model selection and tuning, and final performance is reported on test set.

\paragraph{Data-generating process}

We generate data from a nonlinear varying-coefficient functional regression model with $N=10{,}000$ subjects. We simulate both smooth RBF kernel GP and rough exponential kernel GP. The latent functional components are first generated on a dense computational grid $\mathcal{T}=\{t_1,\ldots,t_{200}\}$ of equally spaced points on $(0,1)$. We then consider two observation designs. In the RBF setting, a common set of $m=50$ locations is randomly selected and shared across all subjects. In the exponential-kernel setting, each subject is observed at $m=50$ independently sampled locations from $\mathrm{Unif}(0,1)$, resulting in a subject-specific irregular design. However, the common-grid design is also used in the exponential-kernel setting for GPFR \textbf{only} because the implementation does not support subject-specific observation time points.

The data-generating process is defined as
\[
Y_i(t)=X_i^\top\alpha_i(t)+\varepsilon_i(t),
\qquad
\varepsilon_i(t)\sim\mathcal N(0,0.7^2),
\]
where
\begin{align*}
\alpha_i(t)
&= \left(
u_{i1}(t),\ldots,u_{i4}(t), \frac{u_{i5}^2(t)}{1+u_{i5}^2(t)} \right)^\top,\\
u_{ir}(t) &= \sum_{k=1}^{3}z_{ik}b_{rk}(t), \qquad r=1,\ldots,5,\\
z_{ik} &\overset{\mathrm{iid}}{\sim}\mathcal N(0,1), \qquad X_i\overset{\mathrm{iid}}{\sim}\mathcal N_5(0,I_5).
\end{align*}

We consider two covariance kernels for generating the GP trajectories \(b_{rk}\) which represent different levels of functional smoothness. In the smooth setting, we use an RBF kernel $
K(s,t)=\exp\left\{-\frac{(s-t)^2}{2(0.1)^2}\right\}$ which produces infinitely differentiable sample paths. For the rough setting, we use an exponential kernel $K(s,t)=\exp\left\{-\frac{|s-t|}{1.2}\right\}$ which generates continuous but non-differentiable sample path. 
\paragraph{Metrics}

We evaluate test-set performance using root mean squared prediction error (RMSPE) based on the posterior mean. Dense RMSPE for \(f\) compares the estimated latent function \(\hat f_i(t)\) with the true noiseless function \(f_i(t)\) over the full dense grid \(\mathcal T\). Sparse RMSPE for \(f\) evaluates the same quantity only at the observed test locations. Sparse RMSE for \(y\) compares predictions with the noisy observations \(y_{ij}\) at the observed test locations. Thus, the two \(f\)-based metrics assess latent-function recovery. Sparse RMSE for \(y\) measures predictive accuracy for the observed noisy responses. We also consider the 95\% coverage of the true latent function and the posterior credible interval to assess uncertainty quantification.
\begin{figure*}[t]
\centering

\begin{subfigure}{0.24\textwidth}
    \includegraphics[width=\linewidth]{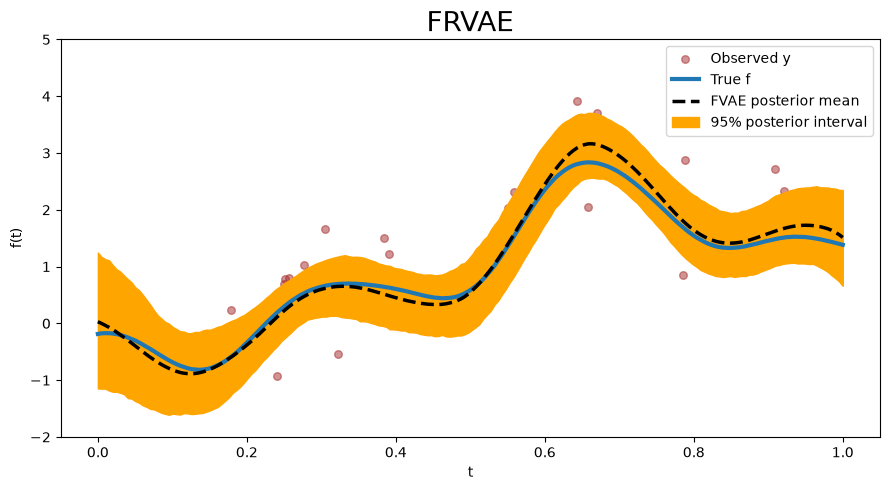}
    \caption{FRVAE}
\end{subfigure}
\begin{subfigure}{0.24\textwidth}
    \includegraphics[width=\linewidth]{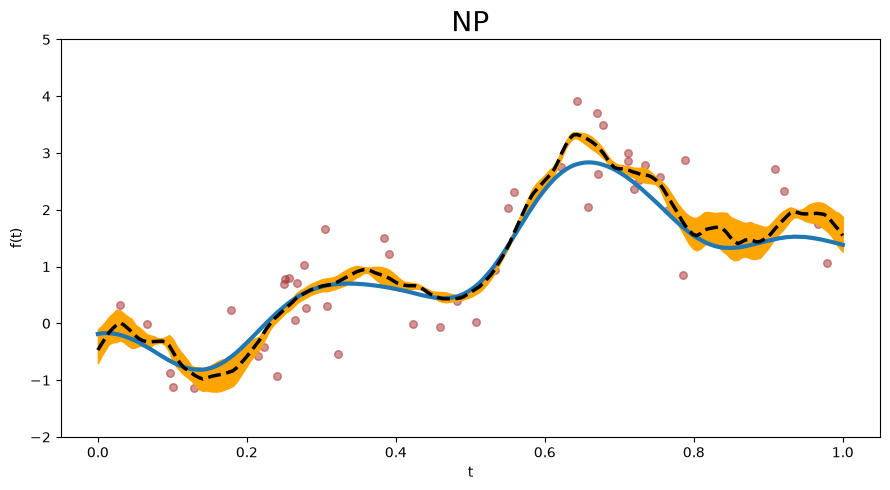}
    \caption{Neural Process}
\end{subfigure}
\begin{subfigure}{0.24\textwidth}
    \includegraphics[width=\linewidth]{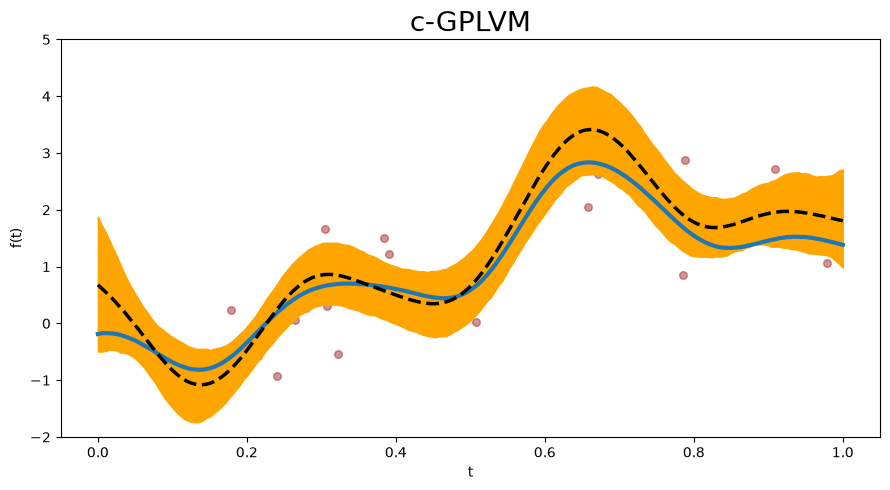}
    \caption{c-GPLVM}
\end{subfigure}
\begin{subfigure}{0.24\textwidth}
    \includegraphics[width=\linewidth]{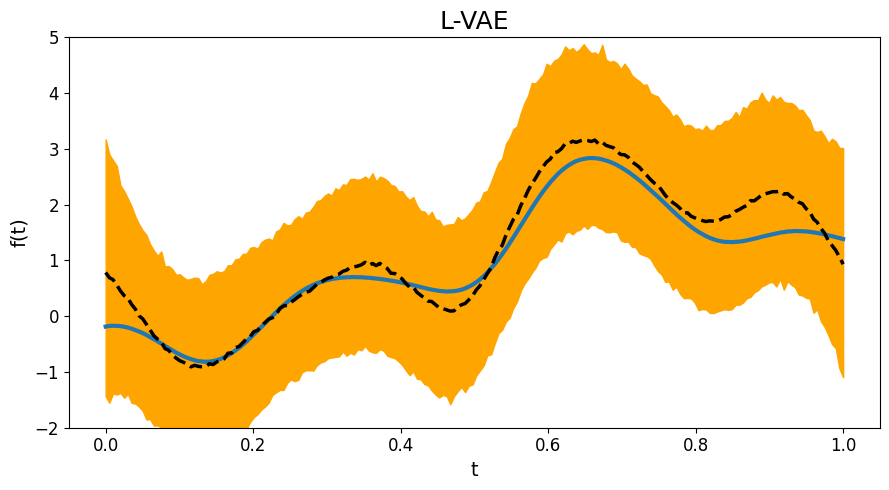}
    \caption{L-VAE}
\end{subfigure}

\vspace{0.5em}

\begin{subfigure}{0.24\textwidth}
    \includegraphics[width=\linewidth]{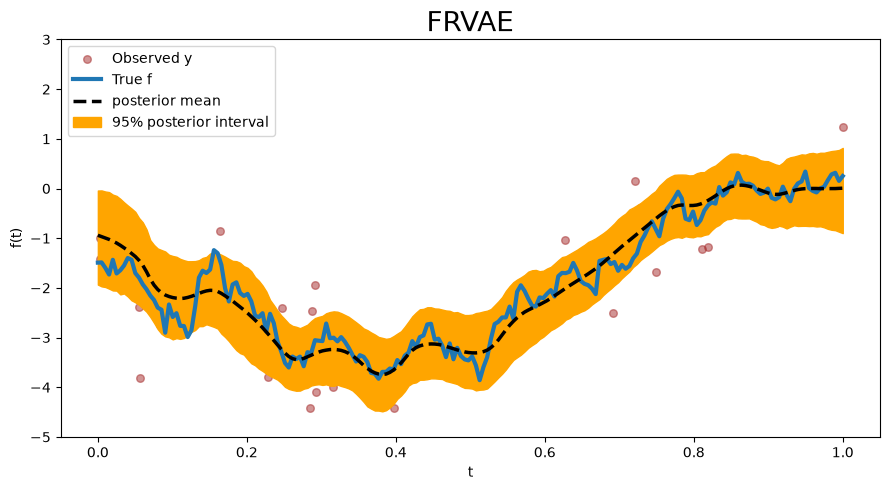}
\end{subfigure}
\begin{subfigure}{0.24\textwidth}
    \includegraphics[width=\linewidth]{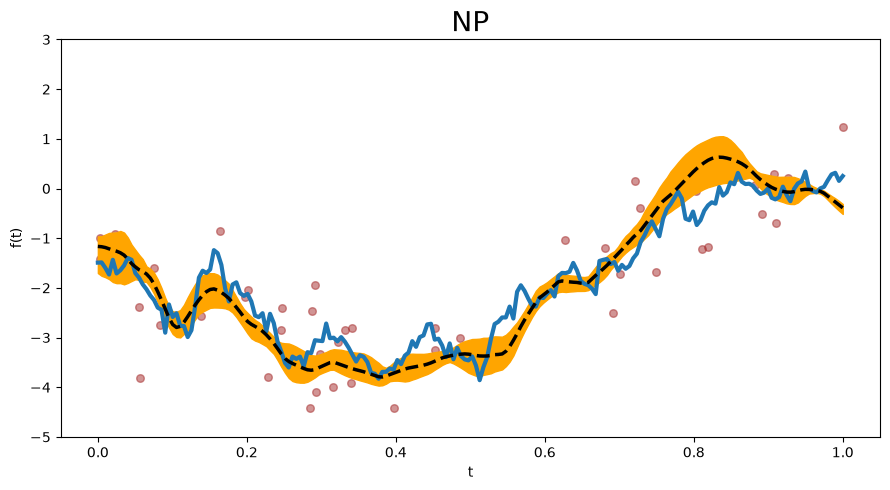}
\end{subfigure}
\begin{subfigure}{0.24\textwidth}
    \includegraphics[width=\linewidth]{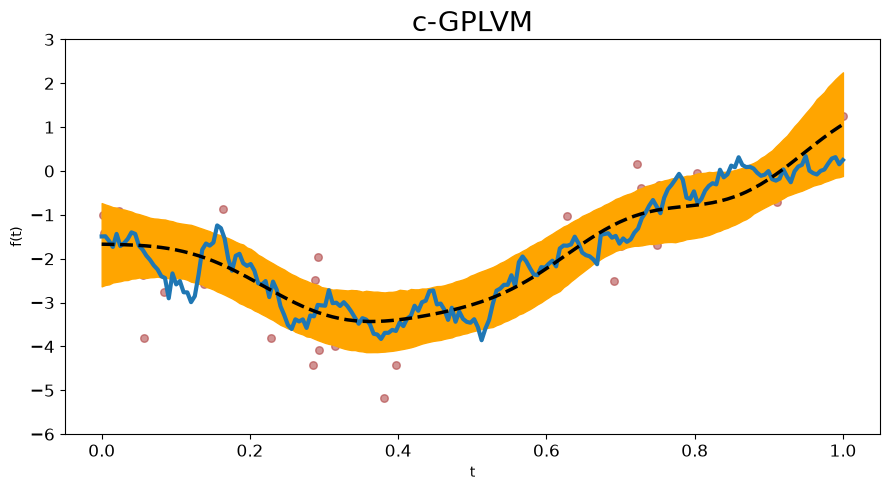}
\end{subfigure}
\begin{subfigure}{0.24\textwidth}
    \includegraphics[width=\linewidth]{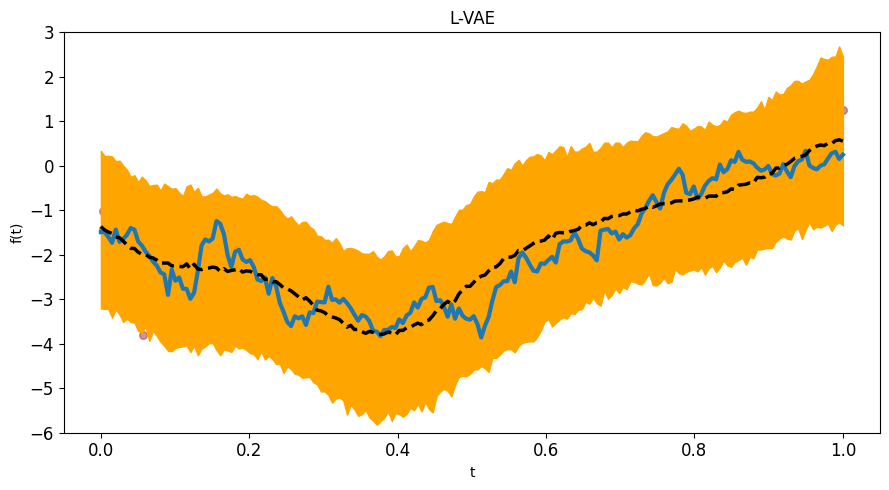}
\end{subfigure}

\caption{
Posterior reconstruction for representative test subjects under the RBF (top row) and exponential-kernel (bottom row) settings. Points denote observed responses, solid curves denote the true latent function, dashed curves denote posterior means, and shaded regions denote 95\% pointwise posterior intervals.
}
\label{fig:posterior_comparison}
\end{figure*}

\paragraph{Prediction} According to Table~\ref{tab:simulation_prediction}, under the exponential-kernel setting, FRVAE achieves the best performance in true signal recovery, indicating stronger robustness when the underlying trajectories are rough and non-differentiable. Under the RBF setting, FRVAE performs slightly worse than GPFR and LVAE but remains competitive across all metrics. This is expected as the true RBF kernel is provided to L-VAE and GPFR. This shows that our method is more robust to underlying function smoothness.

\begin{table}[t]
\centering
\caption{Pointwise uncertainty quantification under RBF and exponential kernels.}
\label{tab:uq_kernel}
\resizebox{\columnwidth}{!}{%
\begin{tabular}{lcccc}
\hline
& \multicolumn{2}{c}{Exponential} 
& \multicolumn{2}{c}{RBF} \\
\cline{2-3} \cline{4-5}
Method 
& Coverage $\uparrow$ & Width $\downarrow$
& Coverage $\uparrow$ & Width $\downarrow$ \\
\hline
FRVAE     & 0.830 & 1.361 & 0.948 & 1.592 \\
c-GPLVM  & 0.806 & 1.506 & 0.962 & 1.751 \\
GPFR     & 0.675 & 1.167 & 0.943 & 1.423 \\
NP       & 0.442 & 0.764 & 0.503 & 0.740 \\
L-VAE    & 0.998 & 3.550 & 0.993 & 3.376 \\
\hline
\end{tabular}%
}
\end{table}

\paragraph{Uncertainty Quantification} Table \ref{tab:uq_kernel} compares pointwise 95\% coverage and interval width. FRVAE achieves near-nominal coverage with relatively narrow intervals under the RBF setting and remains competitive under the rough exponential setting, although some undercoverage remains. NP substantially underestimates latent uncertainty, whereas L-VAE produces considerably wider and conservative intervals. c-GPLVM also yields wider intervals than FRVAE. The qualitative comparison can be found in figure \ref{fig:posterior_comparison}. Additional qualitative results can be found in appendix \ref{app: plots}.

\section{Real Data}

\begin{table*}[t]
\centering
\small
\setlength{\tabcolsep}{4pt}
\renewcommand{\arraystretch}{1.05}

\begin{tabular}{cclccccc}
\toprule
$S$ & $T$ & Metric
& FRVAE
& c-GPLVM
& FoSR + FPCA
& Neural Process
& L-VAE \\
\midrule

\multirow{2}{*}{15}
& \multirow{2}{*}{20}
& Fitted RMSE
& 7.091
& 6.898
& 6.912
& 9.224
& \textbf{6.617}
\\
&& Held-out interpolation RMSE
& \textbf{7.755}
& 7.991
& 8.578
& 9.469
& 8.918
\\

\midrule

\multirow{2}{*}{10}
& \multirow{2}{*}{12}
& Fitted RMSE
& 7.107
& 7.070
& \textbf{6.353}
& 9.875
& 6.385
\\
&& Held-out interpolation RMSE
& \textbf{8.285}
& 8.631
& 9.067
& 11.087
& 9.004
\\

\midrule

\multirow{2}{*}{5}
& \multirow{2}{*}{6}
& Fitted RMSE
& 7.567
& 8.161
& 5.454
& \textbf{5.392}
& 5.919
\\
&& Held-out interpolation RMSE
& \textbf{9.451}
& 9.509
& 12.995
& 12.766
& 10.287
\\

\bottomrule
\end{tabular}

\caption{
Test-set results under different numbers of observed stations $S$ and time points $T$.
Fitted RMSE is evaluated at observed station--time points, whereas held-out interpolation RMSE is evaluated at locations excluded from model input.
}
\label{tab:realdata_results}
\vspace{-5mm}
\end{table*}

\paragraph{Data Description}
We evaluate the proposed method using hourly ground-level ozone measurements collected at monitoring stations in Texas from 2022 to 2024, based on data from the United States Environmental Protection Agency. The dataset contains 929 daily spatiotemporal ozone fields, with measurements available over 24 hourly time points and up to 66 monitoring stations. For each day \(i\), the response consists of ozone concentrations in ppb observed over multiple monitoring locations and hourly time points. Let \(y_i(t,s)\) denote the ozone concentration on day \(i\), at hour \(t\), and monitoring location \(s\). Each monitoring location is represented by its longitude and latitude. Time and spatial coordinates are scaled to \([0,1]\) before model fitting, and we define the joint spatiotemporal index as $u=(t,s_1,s_2)$,
where \(s_1\) and \(s_2\) denote the scaled spatial coordinates.

The covariates include temperature and wind measurements, together with seasonal and long-term temporal features, including \(\sin(2\pi d_i/365)\), \(\cos(2\pi d_i/365)\), and year, where \(d_i\) denotes the day of year.

We compare FRVAE with c-GPLVM, FoRS with FPCA, L-VAE, and neural processes, as these methods can naturally accommodate multivariate spatiotemporal inputs.

\paragraph{Results}
\label{subsec:ozone_results}
We evaluate each method using two metrics, namely fitted RMSE and held-out RMSE. For each day, we randomly select \(S\) monitoring stations and \(T\) hourly time points, and use the resulting \(S\times T\) station - time observations as the input to the model. After fitting or inferring the subject-specific representation from these observations, we predict ozone concentrations at all available station-time locations for that day. The fitted RMSE is computed over the selected observations, while the held-out interpolation RMSE is computed over all remaining available locations that were not included in the input. Thus, the fitted RMSE measures reconstruction of the observed subset, whereas the held-out interpolation RMSE evaluates recovery of the underlying spatiotemporal field at unobserved locations.

Table ~\ref{tab:realdata_results} reports results under three \(S\times T\) settings. As the number of observed stations and time points decreases, the interpolation task becomes more challenging and the held-out RMSE increases for all methods. FRVAE achieves the lowest held-out interpolation RMSE in all three settings. In contrast, L-VAE attains lower fitted RMSE in the two denser settings, while neural processes attain the lowest fitted RMSE in the sparsest setting, but both exhibit larger errors at held-out locations. This distinction suggests that accurately reconstructing the observed subset does not necessarily translate into better recovery of the full spatiotemporal field. FRVAE remains competitive in fitted reconstruction while providing consistently stronger interpolation performance, particularly as the observations become sparser.

\section{Discussion}
We introduced FRVAE, a generative framework for nonlinear varying-coefficient functional regression. The model represents subject-specific coefficient functions through a low-dimensional latent process and nonlinear decoder, while a permutation-invariant encoder enables inference from sparse and irregular observations. Across smooth and rough simulation settings, FRVAE achieved competitive latent-function recovery and informative uncertainty quantification without requiring a prespecified covariance family. The real-data study further demonstrated effective interpolation for spatiotemporal functional data.

The nonlinear representation provides greater flexibility than classical linear basis models, but at the cost of reduced interpretability, and its uncertainty quantification depends on the adequacy of the variational approximation. Future work may consider richer posterior families, stronger theoretical guarantees for functional recovery and uncertainty quantification, and extensions for heterogeneous functional populations.

\clearpage
\section*{AI Use Statement}
Generative AI tools were used during this work to assist with software implementation and debugging, examination of mathematical arguments and proof structure, and proof-reading the manuscript for clarity and presentation. They were also used to assist with formatting tables and figures and with identifying relevant issues in the presentation of related work. All AI-assisted code, mathematical arguments, claims, citations, and written content were independently reviewed and verified by the authors. The authors take full responsibility for the final content of this work.

\bibliographystyle{plainnat}
\bibliography{references}
\clearpage
\section*{Checklist}

\begin{enumerate}

  \item For all models and algorithms presented, check if you include:
  \begin{enumerate}
    \item A clear description of the mathematical setting, assumptions, algorithm, and/or model. \textbf{Yes}
    \item An analysis of the properties and complexity (time, space, sample size) of any algorithm. \textbf{Yes}
    \item (Optional) Anonymized source code, with specification of all dependencies, including external libraries. \textbf{No}
  \end{enumerate}

  \item For any theoretical claim, check if you include:
  \begin{enumerate}
    \item Statements of the full set of assumptions of all theoretical results. \textbf{Yes}
    \item Complete proofs of all theoretical results. \textbf{Yes}
    \item Clear explanations of any assumptions. \textbf{Yes}
  \end{enumerate}

  \item For all figures and tables that present empirical results, check if you include:
  \begin{enumerate}
    \item The code, data, and instructions needed to reproduce the main experimental results (either in the supplemental material or as a URL). \textbf{Yes}
    \item All the training details (e.g., data splits, hyperparameters, how they were chosen). \textbf{Yes}
    \item A clear definition of the specific measure or statistics and error bars (e.g., with respect to the random seed after running experiments multiple times). \textbf{Yes}
    \item A description of the computing infrastructure used. (e.g., type of GPUs, internal cluster, or cloud provider). \textbf{Yes}
  \end{enumerate}

  \item If you are using existing assets (e.g., code, data, models) or curating/releasing new assets, check if you include:
  \begin{enumerate}
    \item Citations of the creator If your work uses existing assets.  \textbf{Yes}
    \item The license information of the assets, if applicable. \textbf{Yes}
    \item New assets either in the supplemental material or as a URL, if applicable. \textbf{Yes}
    \item Information about consent from data providers/curators. \textbf{Not applicable}
    \item Discussion of sensible content if applicable, e.g., personally identifiable information or offensive content. \textbf{Not applicable}
  \end{enumerate}

  \item If you used crowdsourcing or conducted research with human subjects, check if you include:
  \begin{enumerate}
    \item The full text of instructions given to participants and screenshots. \textbf{Not applicable}
    \item Descriptions of potential participant risks, with links to Institutional Review Board (IRB) approvals if applicable. \textbf{Not applicable}
    \item The estimated hourly wage paid to participants and the total amount spent on participant compensation. \textbf{Not applicable}
  \end{enumerate}

\end{enumerate}

\onecolumn
\raggedbottom
\aistatstitle{Supplementary Materials}
\appendix
\section{Proof of Proposition~\ref{prop:posterior invariance}}
\label{app: prop1}

\begin{proof}
Fix a subject $i$. By Bayes' rule,
\[
p(C_i\mid \mathcal D_i,\sigma_y^2)
\propto
p(C_i)\,p(\mathcal D_i\mid C_i,\sigma_y^2).
\]
For each distinct $u_{ij}$, let
\[
\alpha_{ij}:=\alpha_i(u_{ij}).
\]
Under the generative model, the latent variables $\alpha_{ij}$ are independent
across distinct times conditional on $C_i$, and condition on $\alpha_{ij}$, $\mathcal{D}_{ij}$ are independent. Therefore
\begin{align*}
    p(\mathcal D_i\mid C_i,\sigma_y^2)
&= \int \prod_{j = 1}^{J} p(\mathcal{D}_{ij}\mid \alpha_{ij}, \sigma_y^2)p(\alpha_{ij}\mid C_i, u_{ij}) d\alpha_{i1}...d\alpha_{iJ} \\
&= \prod_{j=1}^{J} \int  p(\mathcal{D}_{ij}\mid \alpha_{ij}, \sigma_y^2)p(\alpha_{ij}\mid C_i, u_{ij}) d\alpha_{ij} \\
&= \prod_{j=1}^{J}
p(\mathcal D_{ij}\mid C_i,u_{ij},\sigma_y^2),
\end{align*}
with
\[
p(\mathcal D_{ij}\mid C_i,u_{ij},\sigma_y^2)
=
\int
p(\alpha_{ij}\mid C_i,u_{ij})
\prod_{k=1}^{K}
p(Y_{ijk}\mid \alpha_{ij},X_{ijk},\sigma_y^2)
\,d\alpha_{ij}.
\]

The outer product over $j$ is unchanged by any permutation of the time blocks,
and the inner product over $k$ is unchanged by any permutation of observations
within each time block.  Therefore the likelihood, and hence the posterior, is unchanged under the two nested permutations. This proves the claim.
\end{proof}

\section{Formal Statement of Corollary~\ref{cor:VI}}
\begin{corollary}[Nested permutation invariance of the variational projection]
\label{cor:VI}
Fix \(\sigma_y\), and let
\[
\mathcal Q
=
\{q_{\mu,\Sigma}:q_{\mu,\Sigma}=\mathcal N(\mu,\Sigma),\;(\mu,\Sigma)\in\Theta\}
\]
be the Gaussian variational family used to approximate \(p(C_i\mid \mathcal D_i,\sigma_y)\). Define the set of optimal variational parameters by
\[
\mathcal M^*(\mathcal D_i)
=
\arg\min_{(\mu,\Sigma)\in\Theta}
D_{\mathrm{KL}}
\left(
q_{\mu,\Sigma}(C_i)
\,\middle\|\,
p(C_i\mid \mathcal D_i,\sigma_y)
\right).
\]
For any nested permutation \(\pi(\mathcal D_i)\) of the subject-level data,
\[
\mathcal M^*(\pi(\mathcal D_i))
=
\mathcal M^*(\mathcal D_i).
\]
Hence there exists a permutation-invariant selection of minimizers. 
In particular, if the minimizer is unique, then the optimal variational parameters satisfy
\[
\mu^*(\pi(\mathcal D_i))=\mu^*(\mathcal D_i),
\qquad
\Sigma^*(\pi(\mathcal D_i))=\Sigma^*(\mathcal D_i).
\]
\end{corollary}

Since there always exists a permutation invariant estimator, we should parameterize DNN to be permutation invariant.

\begin{proof}
    Now consider the variational inference problem
\[
\arg \min_{q \in \mathcal{Q}} D_{KL}\left(q_{\mu,\Sigma}(C_i) \| p(C_i\mid \mathcal{D}_i, \sigma_y^2)\right)
\]

Since the posterior is permutation invariant, it follows that 
\[
\arg \min_{q \in \mathcal{Q}} D_{KL}(q_{\mu, \Sigma}(C_i) \| p(C_i\mid \pi(\mathcal{D}_i), \sigma_y^2))
= \arg \min_{q \in \mathcal{Q}} D_{KL}(q_{\mu,\Sigma}(C_i) \| p(C_i\mid  \mathcal{D}_i, \sigma_y^2))
\]

and let \(\mathcal M^*(\mathcal D_i)
=
\{(\mu,\Sigma)\in\Theta : (\mu,\Sigma) \text{ minimizes the KL objective}\}.\) 
\[\mu^*(\pi(D_i)) \in M^* \implies \mu^*(D_i) \in M^*  \]
\[ \Sigma^*(\pi(D_i)) \in M^* \implies \Sigma^*(D_i) \in M^* \]

This proves the existence of permutation-invariant selection of minimizers.
\end{proof}

\section{Proof of Proposition~\ref{prop2:nested_aggregation}}
\begin{proof}
Fix \(C\), \(t_{ij}\), and \(\sigma_y\). The block marginal likelihood is
\[
\ell_{ij}(C)
=
p(\mathcal D_{ij}\mid C,t_{ij},\sigma_y^2).
\]
By the block-level permutation invariance, the map
\[
\mathcal D_{ij}\mapsto \log \ell_{ij}(C)
\]
is permutation invariant with respect to the elements of \(\mathcal D_{ij}\).
Therefore, by lemma \ref{lem: deepsets}, there exist functions
\(\phi_{s,C,t_{ij}}\) and \(\rho_{s,C,t_{ij}}\) such that
\[
\log \ell_{ij}(C_i)
=
\rho_{C_i}
\left( t_{ij},
\sum_{k=1}^{K}
\phi_{C_i}(X_{ijk},Y_{ijk},t_{ij})
\right).
\]

Next, the subject-level likelihood factorizes as
\[
p(\mathcal D_i\mid C,\sigma_y^2)
=
\prod_{j=1}^{J}\ell_{ij}(C).
\]
Hence, by Bayes' rule,
\[
\log p(C\mid \mathcal D_i,\sigma_y^2)
=
\log p(C)
+
\sum_{j=1}^{J}\log \ell_{ij}(C)
+
\mathrm{const}.
\]
Substituting the block representation gives
\[
\log p(C\mid \mathcal D_i,\sigma_y^2)
=
\log p(C)
+
\sum_{j=1}^{J}
\rho_{C}
\left(t_{ij},
\sum_{k=1}^{K}
\phi_{C}(X_{ijk},Y_{ijk}, t_{ij})
\right)
+
\mathrm{const}.
\]
Thus, for each fixed \(C_i\), the posterior objective admits a two-stage
aggregation structure: a permutation-invariant aggregation within each block,
followed by an additive aggregation across blocks.
\end{proof}

\section{Linear Gaussian Case} \label{app:linear_case}
In the linear-Gaussian model with $T$ being a known linear transformation $W$, the posterior distribution $p(C_i \mid \mathcal{D}_i, \sigma_y)$ depends
    on $\mathcal D_i$ through both first- and second-order pooled sufficient statistics.

\begin{proof}
        Let $W$ be a known transformation, with known basis function $b(u)$, then 
        $$
        Y_{ij} = X_{ij}^{\intercal}WC_ib(u_{ij}) + X_{ij}^{\intercal}\varepsilon(u_{ij}) + \nu_{t_{ij}}
        $$
        For notational simplicity, we drop the subscript $i$ in the derivation below, and let $u_{j}$ represents the distinct functional indices, with repetition of $K$ times. Let $Y_{jk}, X_{jk}$ be the $k^{\text{th}}$ repetition associated with $u_j$, $Y_j = [Y_{j1} \, \, ... Y_{jK}]^{\intercal}, X_j = [X_{j1} \,\, ... X_{jK}]^\intercal$. Since $X_j\varepsilon(u_j) \sim N(0, X_jX_j^{\intercal}\sigma_\alpha^2)$, let $\Sigma_j = \sigma_\alpha^2X_jX_j^{\intercal} + \sigma_y^2I_{K}$, we have
        \begin{align*}
            &p(C \mid \sigma_y^2, Y_1,...Y_J) \\
            \propto & \, \exp\left(\sum_{m,l}\frac{-C_{ml}^2}{2}\right) 
            \exp\left(-\frac{1}{2}\sum_{j}\left[Y_{j} - X_jWCb(u_j)\right]^{\intercal} \Sigma_j^{-1}\left[Y_{j} - X_jWCb(u_j)\right]\right)
        \end{align*}
        
        Let $C_v:= \text{vec}(C)$, $Y$ be the stacked vector of $Y_1,...,Y_J$, $H_j = b'(u_j)\otimes X_jW$, $H = [H_1^{\intercal},...H_J^{\intercal}]^{\intercal}$, $\Sigma = \text{diag}(\Sigma_1,...\Sigma_J
        )$, then
        \begin{align*}
            &p(C_v \mid \sigma_y, Y_1,...Y_J) \\
            \propto&\,\exp(-\frac{1}{2}C_v'C_v)\exp\left(-\frac{1}{2}\sum_{j}[Y_j - (b^{\intercal}(u_j)\otimes X_jW)C_v]^{\intercal}\Sigma_j^{-1}[Y_j - (b^{\intercal}(u_j)\otimes X_jW)C_v]\right) \\
            \propto& \,\exp(-\frac{1}{2}C^{\intercal}_v C_v)\exp
            \left(-\frac{1}{2} (Y-HC_v)^{\intercal}\Sigma^{-1}(Y-HC_v)\right) \\
            \propto& \exp\left(-\frac{1}{2}(C_v - \mu)^{\intercal}\Sigma_{\text{new}}^{-1}(C_v - \mu)\right)
        \end{align*}
        where 
        \begin{align*}
            \Sigma_{new} &= (H^\intercal\Sigma^{-1}H + I_{rq})^{-1}\\
            \mu &= \Sigma_{new}H^\intercal\Sigma^{-1}Y
        \end{align*}

Since $\Sigma$ is block diagonal, we have
$$
H^{\intercal}\Sigma^{-1}Y = \sum_j H^{\intercal}_j \Sigma^{-1}_j Y_j , \qquad H^\intercal \Sigma^{-1}H = \sum_j H_j^T \Sigma_j^{-1}H_j
$$

Hence, conditional on the observed covariates and functional indices and by block-diagonal multiplication, the
posterior depends on the data through the pooled statistics
\[
\sum_{j=1}^J H_j^\top\Sigma_j^{-1}Y_j
\qquad\text{and}\qquad
\sum_{j=1}^J H_j^\top\Sigma_j^{-1}H_j,
\]
which correspond to first- and second-order pooled information, respectively.
\end{proof}

\section{Proof of Theorem \ref{thm:posterior_approximation}}
Consider the posterior log-likelihood

\begin{align*}
  &\log p(C_i \mid \mathcal{D}_i, \sigma_y^2) \\
= & \log p(C_i) + \log p(\mathcal{D}_i \mid C_i, \sigma_y^2) - \log p(\mathcal{D}_i \mid \sigma_y^2)
\end{align*}

Note that 
\begin{align*}
    \log p(\mathcal{D}_i \mid C_i, \sigma_y^2) &= \log \int p(\mathcal{D}_i \mid \alpha_i, \sigma_y^2)p(\alpha_i \mid C_i) d\alpha_i \\
    &= \log \int \prod_{j}p(\mathcal{D}_{ij} \mid \alpha_{ij}, \sigma_y^2) p(\alpha_{ij}\mid C_i) d\alpha_{ij} \\
    &= \log \prod_{j} \int p(\mathcal{D}_{ij} \mid \alpha_{ij}, \sigma_y^2) p(\alpha_{ij}\mid C_i) d\alpha_{ij} \\
    &= \sum_j \log \int p(\mathcal{D}_{ij} \mid \alpha_{ij},\sigma_y^2) p(\alpha_{ij}\mid C_i) d\alpha_{ij} \\
    &= \sum_j A(h(\mathcal{D}_{ij}), u_{ij} ,\sigma_y^2, C_i)
\end{align*}

Where $h(\mathcal{D}_{ij})$ is the sufficient statistics associated with the Gaussian likelihood $p(\mathcal{D}_{ij} \mid \alpha_{ij},\sigma_y^2)$

Let $h_{ij} = h(\mathcal{D}_{ij})$, $h_i = (h_{i1}, ..., h_{iJ}), u_{i} = (u_{i1},..., u_{iJ}),r(h_i, u_i ,\sigma_y, C_i ) = \log p(\mathcal{D}_i \mid C_i, \sigma_y^2)$
We now show that with high probability, we can approximate $r(\cdot)$ with finite dimensional representation.

Assume $r$ is continuous, $\mathcal{H}, \mathcal{U}, \mathcal{C}$ are compact, then there exists finitely many $\phi_k$ such that 
$$
\mathbb{P}\left( h\in \mathcal{H}, C_i \in \mathcal{C}, u_i\in \mathcal{U} \right) \geq 1-\delta
$$
and 
$$
\sup_{h\in \mathcal{H}, C_i \in \mathcal{C}, u_i\in \mathcal{U}} \lvert r( h_i, u_i, \sigma_y ,C_i ) - P_{\text{sym}}\left(\phi_1,... ,\phi_\ell, C_i \right) \rvert \leq \varepsilon 
$$
where $\phi_k$ depends only on $h_i, u_i, \sigma_y$

\begin{proof}
    Pick compact $\mathcal{H}, \mathcal{U}, \mathcal{C}$ such that $\mathbb{P}(h \in \mathcal{H}, u \in \mathcal{U}, C \in \mathcal{C}) \geq 1-\delta$. For notational simplicity, the $sup$ is taken over the above compact set in the following context.
    Let $c_i = \text{vec}(C_i)$ be the vectorized matrix, and for the entries, consider the multi-index $\beta = (\beta_1,...,\beta_{rq})$, where
    $$
     \lvert\beta \rvert = \sum_{m = 1}^{rq} \beta_m, \ c_{i}^\beta = \prod_{m = 1}^{rq} c_{im}^{\beta_m} 
    $$
    In this compact space, since $r$ is continuous, by Stone-Weierstrass theorem, there exists a degree $l$ polynomial $P$ such that

    $$
    \sup \lvert r - P\rvert \leq \varepsilon, \qquad P(h_i, u_i, \sigma_y, c_i) = \sum_{|\beta| \leq l}c_i^{\beta}\rho_\beta(h_i, u_i, \sigma_y )
    $$
    where $\rho_\beta$ are polynomials.
    
    Consider the symmetric polynomial, where $\pi(\cdot)$ denotes a permutation
    $$P_{\text{sym}} = \frac{1}{J!} \sum_{\pi \in S_J} P(\pi(h_i), \pi(u_i), \sigma_y, c_i)$$

    Since $r$ is permutation invariant with respect to $u_i$ and $h_i$,
    \begin{align*}
         & \sup \lvert r - P_{\text{sym}} \rvert \\
        =& \sup \lvert \frac{1}{J!} \sum_{\pi \in S_J} r - P(\pi(h_i), \pi(u_i), \sigma_y, c_i) \rvert \\
        \leq &  \frac{1}{J!} \sum_{\pi \in S_j} \lvert r(\pi(h_i), \pi(u_i),\sigma_y, c_i) - P(\pi(h_i), \pi(u_i),\sigma_y, c_i) \rvert \leq \varepsilon
    \end{align*}
    Since $P_{\text{sym}}$ is a polynomial, 
    $$
    P_{\text{sym}} = \sum_{|\beta| \leq l} c_i^\beta \phi_\beta(h_i,u_i, \sigma_y)
    $$
    where $\phi_\beta(h_i,u_i, \sigma_y)$ is a polynomial and by construction, $P_{\text{sym}}$ is invariant under permutations of block pairs of $(h_{ij}, u_{ij})$, we have 
    \begin{align*}
         P_{\text{sym}}(c_i,\pi(h_i),\pi(u_i),\sigma_y) =  P_{\mathrm{sym}}(c_i,h_i,u_i,\sigma_y)
    \end{align*}
    for every permutation $\pi$. Comparing coefficients of the monomials
    $\{c_i^\beta\}_{|\beta| \leq l}$ gives
    \[
    \phi_\beta(\pi(h_i),\pi(u_i),\sigma_y)= \phi_\beta(h_i,u_i,\sigma_y),
    \]
Thus the coefficient functions $\phi_\beta$ are permutation invariant.

Since there are only finitely many multi-indices
\(\beta\in\mathbb N_0^{rq}\) satisfying \(|\beta|\le l\), define the
finite-dimensional representation
\[
\phi(h_i,u_i,\sigma_y)
=
\left(
\phi_\beta(h_i,u_i,\sigma_y)
\right)_{|\beta|\le l}.
\]
By construction, \(\Phi\) is permutation invariant and does not depend
on \(C_i\). Define
\[
\rho(\phi,c_i)
=
\sum_{|\beta|\le l} c_i^\beta \phi_\beta.
\]
Then
\[
P_{\mathrm{sym}}(h_i,u_i,\sigma_y,c_i)
=
\rho\!\left(\phi(h_i,u_i,\sigma_y),c_i\right),
\]

This completes the proof.

\end{proof}

\section{KL and Marginal Likelihood Evaluation in ELBO}
Conditioned on $C_{1:N}$, $\sigma_y^2$ and $X$, the subject level log-likelihood terms are conditionally independent and 
\begin{align*}
    \mathbb E_{q_{\psi}q_{\lambda}}
\big[\log p_\gamma(Y \mid C_{1:N}, \sigma_y^2, X) \big] = \sum_{i=1}^N\mathbb E_{q_{\psi}q_{\lambda}}
\big[\log p_\gamma(Y_i \mid C_i, \sigma_y^2, X_i) \big]
\end{align*}
We therefore analyze a generic subject $i$.
We define the stacked vector and matrix
\[
Y_{ij} = [Y_{ij1}, \dots, Y_{ijK}]^\top,
\qquad
X_{ij} = [X_{ij1}, \dots, X_{ijK}]^\top.
\]

For each $u_{ij}$, $\alpha(u_{ij}) \mid C_i \sim \mathcal{N}\big(T(C_ib(u_{ij})), \,\sigma_\alpha^2I_d\big)$ and are independent across $j$
\begin{align}
    Y_{ij}\mid C_i,X_{ij},\sigma_y^2
    &\sim \mathcal{N}\left(
    X_{ij}T(C_i b(u_{ij})),
    \sigma_\alpha^2\Sigma_{ij}+\sigma_y^2I_K
    \right), \label{eq:Yij}\\
    \Sigma_{ij}
    &=X_{ij}X_{ij}^\intercal
\end{align}

\begin{align}
     &\mathbb E_{q_\psi q_\lambda}
     \left[
     \log p_\gamma(Y_i\mid C_i,\sigma_y^2,X_i)
     \right] \nonumber\\
    =&-\frac{1}{2}\sum_{j=1}^J
        \mathbb E_{q_\psi q_\lambda}
        \Big[
        \left(Y_{ij}-X_{ij}T(C_i b(u_{ij}))\right)^\intercal
        \left(\sigma_\alpha^2\Sigma_{ij}+\sigma_y^2I_K\right)^{-1}
        \left(Y_{ij}-X_{ij}T(C_i b(u_{ij}))\right) \nonumber\\
    &\qquad\qquad\qquad
    +\log\det\left(\sigma_\alpha^2\Sigma_{ij}+\sigma_y^2I_K\right)
     \Big]+ \text{const}.
\label{eq:recon}
\end{align}

The remaining KL terms admit closed-form expressions since both the prior and variational distributions are independent Gaussian.
\begin{align}
    &D_{\text{KL}}(q_\psi(C_i \mid \mathcal{D}_i, \sigma_y^2)\, \| p(C_i)) = \frac{1}{2}\sum_{l,m}\left( [\mu(D_i)]_{l,m}^2 + [\Sigma_{\psi}]_{l,m} - \log [\Sigma_{\psi}]_{l,m} - 1 \right )
\end{align}

\begin{align}
D_{\mathrm{KL}}\!\left(q_\lambda(\log\sigma_y^2)\,\|\,p(\log\sigma_y^2) \right) =
\frac{1}{2} \left( \log\sigma_0^2-\log\sigma_\lambda^2
+\frac{\exp(\log\sigma_\lambda^2)+(\mu_\lambda-\mu_0)^2}{\sigma_0^2} - 1
\right).
\end{align}
where 
\[
q_\lambda(\log(\sigma_y^2))=\mathcal{N}\!\left(\mu_\lambda,\exp(\log \sigma_\lambda^2)\right),
\]

\[
p(\log(\sigma_y^2))=\mathcal{N}\!\left(\mu_0,\sigma_0^2\right),
\]

\section{Full Algorithm}
\begin{algorithm}[H]
\caption{Training procedure for the proposed model}
\label{alg:training}
\small
\setlength{\abovedisplayskip}{3pt}
\setlength{\belowdisplayskip}{3pt}
\begin{algorithmic}[1]
\Require Subject-level data \(\{\mathcal D_i\}_{i=1}^N\), encoder maps \(h\) and \(\phi\), variational heads \(\mu_\psi\) and \(\Sigma_\psi\), basis network \(b\), transformation \(T\), and model parameters \(\gamma\)

\For{each epoch}

\State Sample a mini-batch \(\mathcal B\subset\{1,\ldots,N\}\)

\State Sample \(\log\sigma_y^2\sim q_\lambda(\log\sigma_y^2)\) and set \(\sigma_y^2=\exp(\log\sigma_y^2)\)

\For{each subject \(i\in\mathcal B\)}

\For{each distinct functional index \(u_{ij}\)}

\State Compute the conditional covariance
\[
\Sigma_{ij}^Y=\sigma_\alpha^2X_{ij}X_{ij}^{\intercal}+\sigma_y^2I_K
\]

\State Compute \(
\Sigma_{ij}^Y=Q_{ij}\Lambda_{ij}Q_{ij}^{\intercal}
\) and whiten
\[
\widetilde Y_{ij}
=
Q_{ij}\Lambda_{ij}^{-1/2}Q_{ij}^{\intercal}Y_{ij},
\qquad
\widetilde X_{ij}
=
Q_{ij}\Lambda_{ij}^{-1/2}Q_{ij}^{\intercal}X_{ij}.
\]

\State Compute the within-location representation
\[
h_{ij}=h(\widetilde X_{ij},\widetilde Y_{ij},u_{ij})
\]

\EndFor

\State Aggregate across distinct functional indices
\[
z_i=\phi\left(\{(h_{ij},u_{ij})\}_{j=1}^J\right)
\]

\State Compute the variational parameters
\[
\mu_i=\mu_\psi(z_i),\qquad
\Sigma_i=\Sigma_\psi(z_i)
\]

\State Sample
\[
C_i=\mu_i+\Sigma_i^{1/2}\odot\varepsilon_i,
\qquad
\varepsilon_i\sim\mathcal N(0,I)
\]

\State Evaluate the basis network \(b(u)\) on the reference grid and obtain the orthogonalized basis \(b^\perp(u)\) using QR decomposition

\State Decode the latent process
\[
\theta_i(u)=C_i b^\perp(u)
\]

\State Decode the coefficient function
\[
\alpha_i(u)=T\!\left(\theta_i(u)\right)
\]

\EndFor

\State Compute the mini-batch ELBO estimator \(\widehat{\mathcal L}\) using \eqref{eq:elbo_minibatch}

\State Update \(\psi\) and \(\gamma\) by stochastic gradient ascent

\State Compute the current residual RMSE and update
\(\lambda\) accordingly

\EndFor
\State Update $\lambda$ by gradient ascend
\end{algorithmic}
\end{algorithm}

\section{Additional Simulation Plots}\label{app: plots}
\begin{figure}[H]
    \centering

    \begin{subfigure}[t]{0.48\textwidth}
        \centering
        \includegraphics[width=\linewidth]{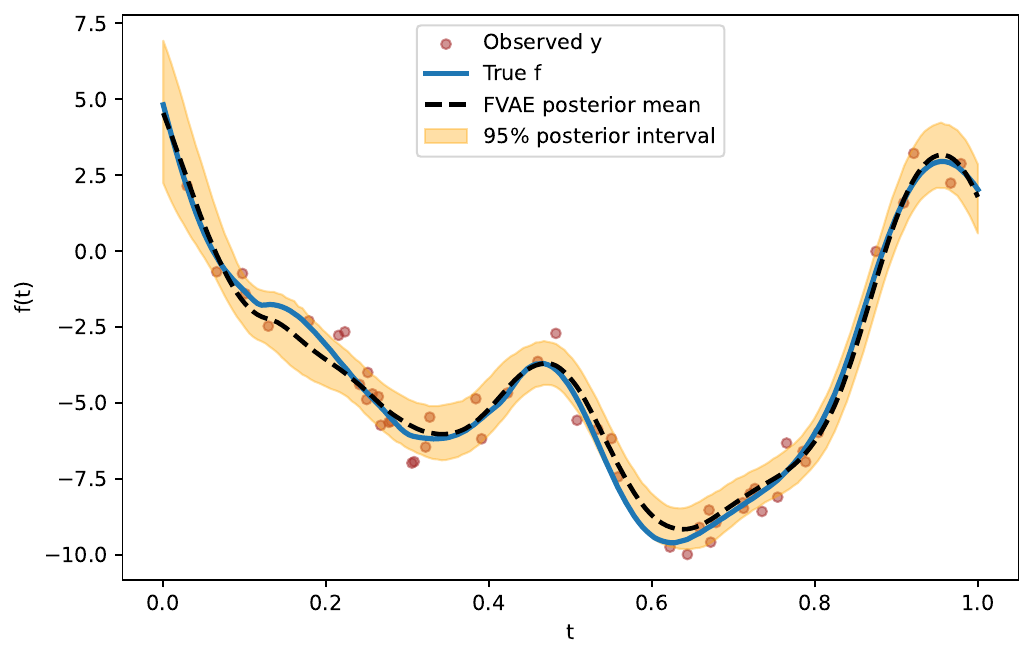}
        \caption{Subject 100}
    \end{subfigure}
    \hfill
    \begin{subfigure}[t]{0.48\textwidth}
        \centering
        \includegraphics[width=\linewidth]{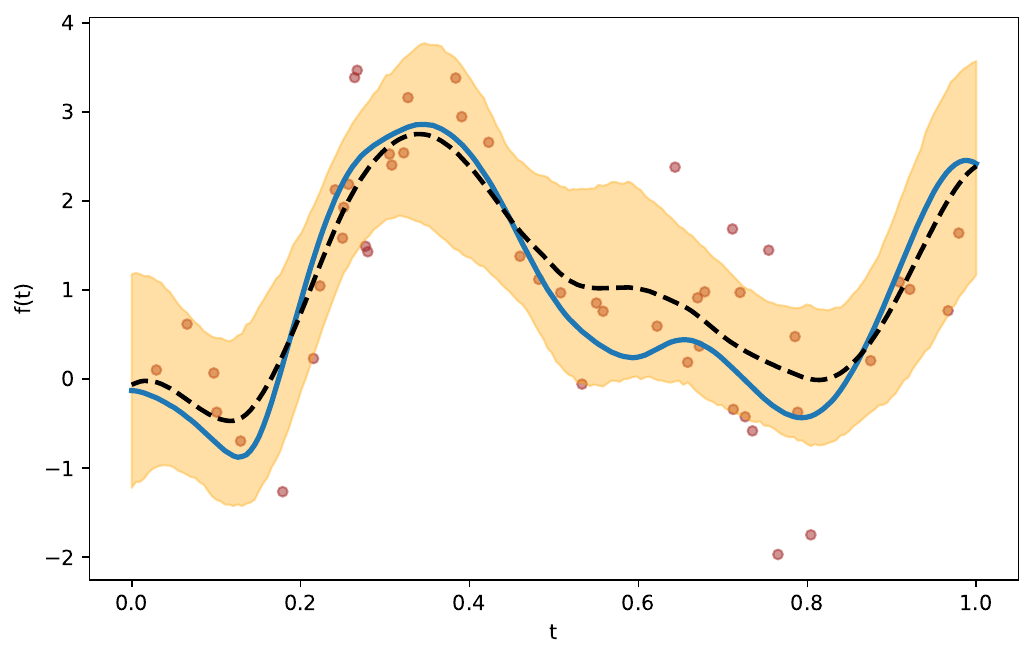}
        \caption{Subject 200}
    \end{subfigure}

    \vspace{0.5em}

    \begin{subfigure}[t]{0.48\textwidth}
        \centering
        \includegraphics[width=\linewidth]{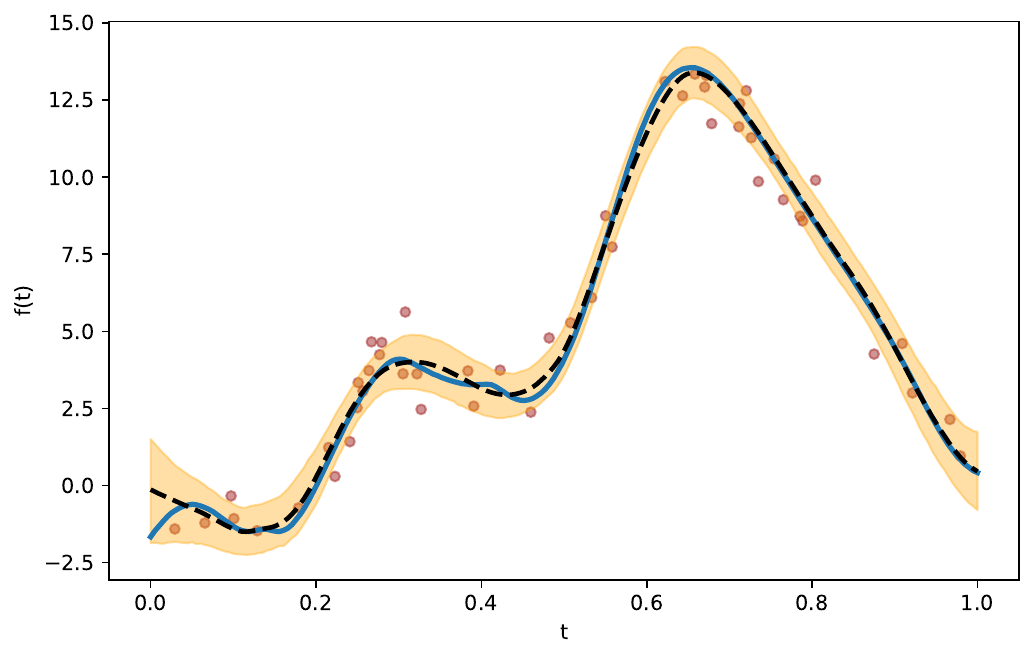}
        \caption{Subject 400}
    \end{subfigure}
    \hfill
    \begin{subfigure}[t]{0.48\textwidth}
        \centering
        \includegraphics[width=\linewidth]{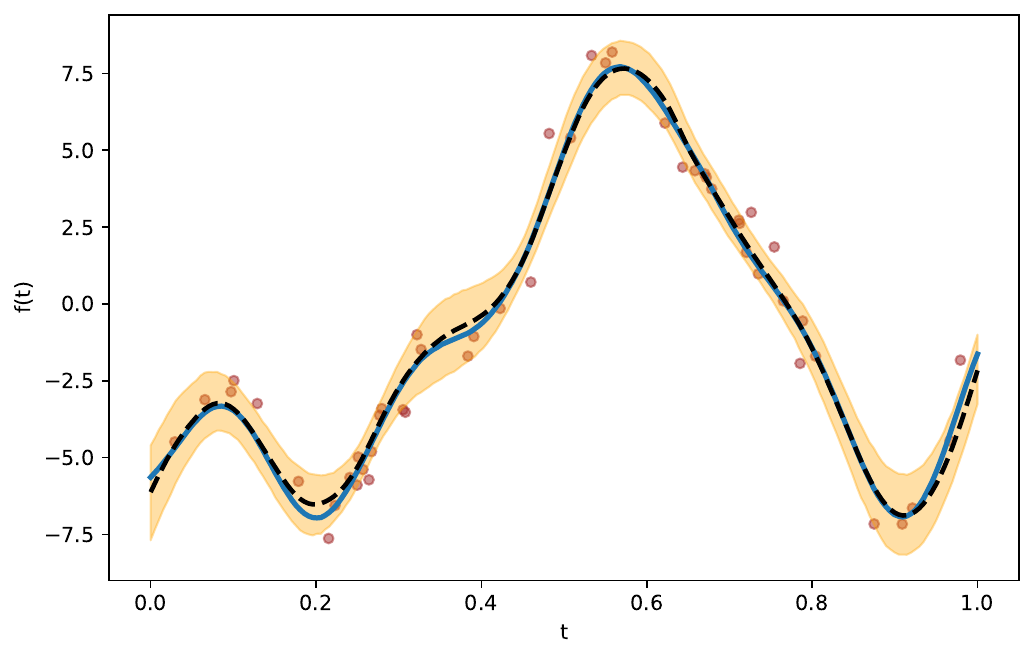}
        \caption{Subject 600}
    \end{subfigure}

    \caption{
    Representative FRVAE posterior reconstructions under the RBF setting.
    Blue curves denote the true latent functions, dashed black curves denote
    posterior means, shaded regions denote 95\% pointwise posterior credible intervals,
    and points denote noisy observations.
    }
    \label{fig:rbf_posterior}
\end{figure}

\begin{figure}[H]
    \centering

    \begin{subfigure}[t]{0.48\textwidth}
        \centering
        \includegraphics[width=\linewidth]{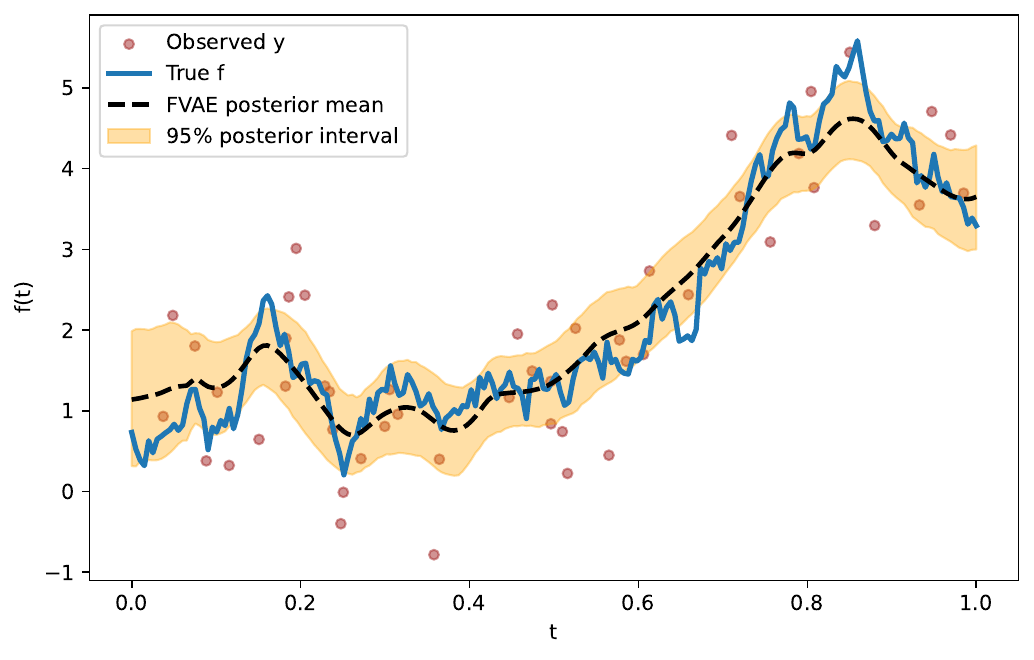}
        \caption{Subject 100}
    \end{subfigure}
    \hfill
    \begin{subfigure}[t]{0.48\textwidth}
        \centering
        \includegraphics[width=\linewidth]{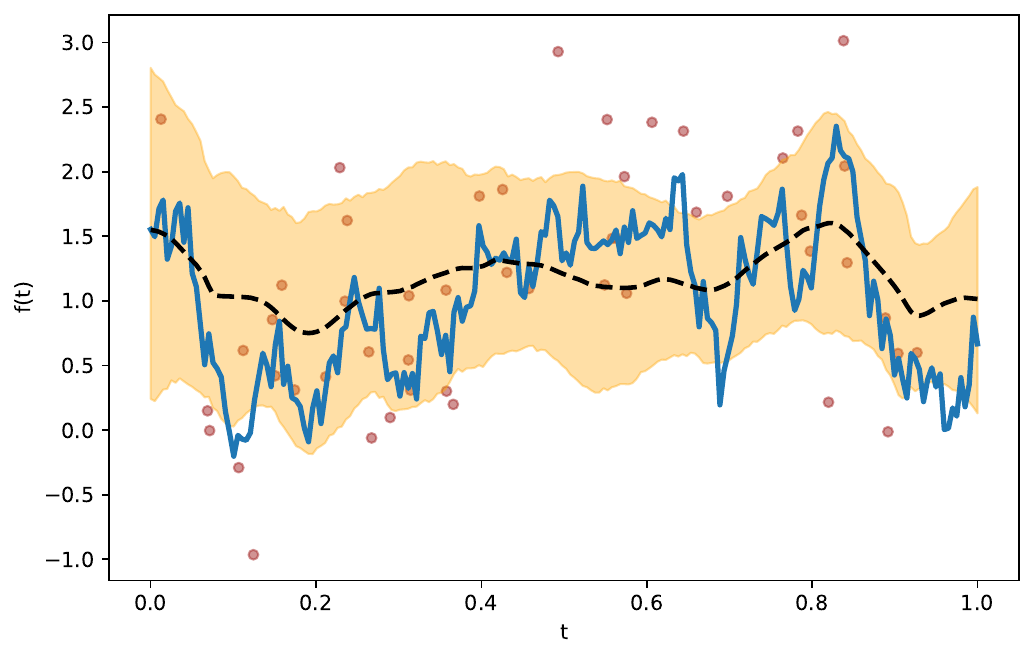}
        \caption{Subject 200}
    \end{subfigure}

    \vspace{0.5em}

    \begin{subfigure}[t]{0.48\textwidth}
        \centering
        \includegraphics[width=\linewidth]{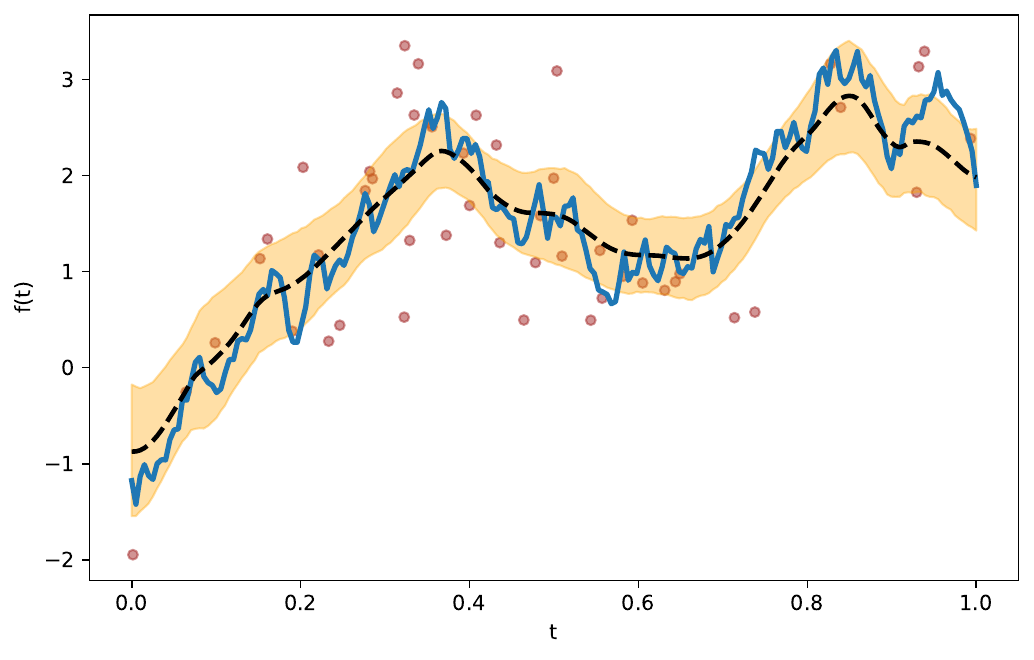}
        \caption{Subject 400}
    \end{subfigure}
    \hfill
    \begin{subfigure}[t]{0.48\textwidth}
        \centering
        \includegraphics[width=\linewidth]{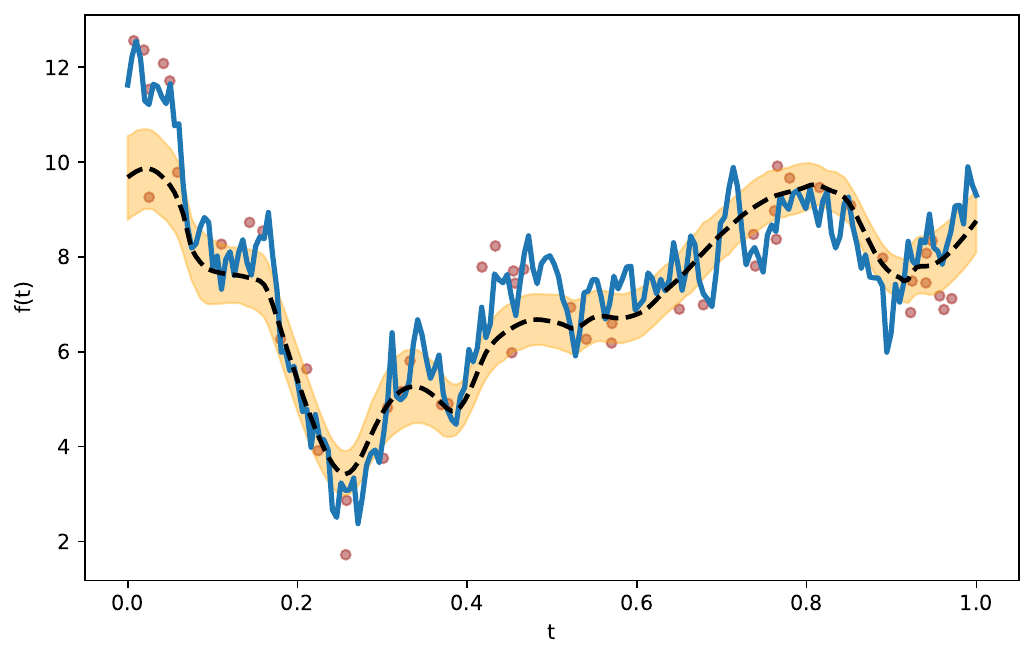}
        \caption{Subject 600}
    \end{subfigure}

    \caption{
    Representative FRVAE posterior reconstructions under the exponential-kernel setting.
    Blue solid curves denote the true latent functions, black dashed curves denote posterior means,
    shaded regions denote 95\% pointwise posterior credible intervals, and points denote noisy observations.
    The examples illustrate variation in reconstruction difficulty across test subjects, including cases with substantial local roughness.
    }
    \label{fig:exp_posterior}
\end{figure}

\clearpage
\section{Implementation Details}

\begin{table}[H]
\centering
\caption{Encoder architecture and hyperparameters used in the experiments.
The nested encoder is implemented using Set Transformer blocks \citep{lee2019set}.}
\label{tab:encoder_config}
\small
\begin{tabular}{lccc}
\toprule
Configuration & RBF & Exponential & Real data \\
\midrule
Hidden dimension
    & 128 & 128 & 256 \\
Attention heads
    & 2 & 2 & 2 \\
Attention layers
    & 1 & 1 & 1 \\
Attention dropout
    & 0.1 & 0.1 & 0.1 \\
PMA seeds
    & 1 & 1 & 1 \\
FFN multiplier
    & 2 & 2 & 2 \\
Mean-head dropout
    & 0.1 & 0.1 & 0.1 \\
Number of basis functions $q$
    & 15 & 30 & 20 \\
\bottomrule
\end{tabular}
\end{table}

\begin{table}[H]
\centering
\caption{FRVAE decoder configurations.}
\label{tab:decoder_config}
\small
\begin{tabular}{lccc}
\toprule
Configuration & RBF & Exponential & Real data \\
\midrule
Decoder hidden dimension
    & 128 & 128 & 128 \\
Basis parameterization
    & Fourier + MLP
    & Fourier + MLP
    & Fourier + MLP \\
\bottomrule
\end{tabular}
\end{table}

\section{Computational Cost}
We additionally compare the computational cost of the neural methods under the simulation setting. All methods are evaluated on the same hardware and data split, and were initialized with a learning rate of $10^{-3}$. All experiments were run on a single NVIDIA A30 GPU with 24 GB of memory.

\begin{table}[H]
\centering
\caption{Approximate computational cost under the exponential-kernel setting.}
\label{tab:runtime}
\small
\begin{tabular}{lccc}
\toprule
Method & Epochs to convergence & Time per epoch & Total time \\
\midrule
FRVAE               & $\sim$800   & $\sim$4.5 s  & $\sim$60 min \\
Neural Process      & $\sim$1200  & $\sim$1.5 s  & $\sim$30 min \\
c-GPLVM             & $\sim$12000 & $\sim$0.16 s & $\sim$32 min \\
L-VAE (pretraining) & $\sim$700   & $\sim$5 s    & $\sim$58 min \\
L-VAE (GP training) & $\sim$100   & $\sim$5 s    & $\sim$8 min \\
\bottomrule
\end{tabular}
\end{table}

\end{document}